\documentclass[]{fairmeta}
\usepackage{amsthm,amsmath,amssymb}
\usepackage{graphicx}
\usepackage{natbib}
\usepackage{subcaption}
\usepackage{algorithm,algorithmicx,algpseudocode}
\usepackage{multirow}
\usepackage{booktabs} 
\usepackage[table]{xcolor}

\newtheorem{theorem}{Theorem}[]

\newtheorem{remark1}[theorem]{Remark}

\title{Minimax H3 Restyle: Taming 33B Video Generation Models for Content-Preserving Style Transfer}
\author{Shiwen Zhang}

\affiliation{StyleEMP.ai}

\code{\url{https://github.com/witcherofresearch/minimax-h3-image-restyle}}
\date{2026.09}

\begin{document}

\abstract{
Minimax H3 is the state-of-the-art video generation model. Meanwhile, it could also be used as an image generation model with some simple training-free modifications, which is not the same with recently released Minimax H3 Image model. Yet we found that H3 video models could not conduct style transfer tasks ideally, neither on video style transfer nor image style transfer. In this report, we demonstrate how to train a content-preserving image style transfer model based on the 33B Minimax H3 Video FL2VA model. This restyle model could also be used for multi-subject-driven image generation. The model was open-sourced a few months ago, thus this report serves as a brief introduction for the training method. We utilize the Anti-CFG-Distillation loss and distinguish content reference, style reference, target image via frame indices on temporal dimension. This is the first content-preserving style transfer model trained on H3 Video models.

}

\maketitle

\section{Introduction}
Minimax H3 \citep{h3} is the state-of-the-art video generation model. It has been noticed by open-source community that H3 could also be applied to image generation via certain training-free modifications, much earlier than the recently released H3-Image \citep{h3image}  for image generation purpose  specifically.
In this technical report, we will first introduce how to change H3 video models to an image generator. Then we will demonstrate that H3 video models do not work on content-preserving style transfer \citep{gatys2016image,telestyle,telestylev2}, given a content reference and a style reference. Finally, we explore how to train an content-preserving style transfer model based on the 33B H3 FL2VA, introducing Anti-CFG-Distillation loss, reference-target distinguish with frame indices. Please note it is not trained on recent H3 Image model and the Lora does not work on H3 Image \citep{h3image}.
 The model was trained in September 2026 with my  H100 GPUs supported by a venture capital.

\begin{figure}[!ht]
    \centering
     \includegraphics[width=0.9\linewidth]{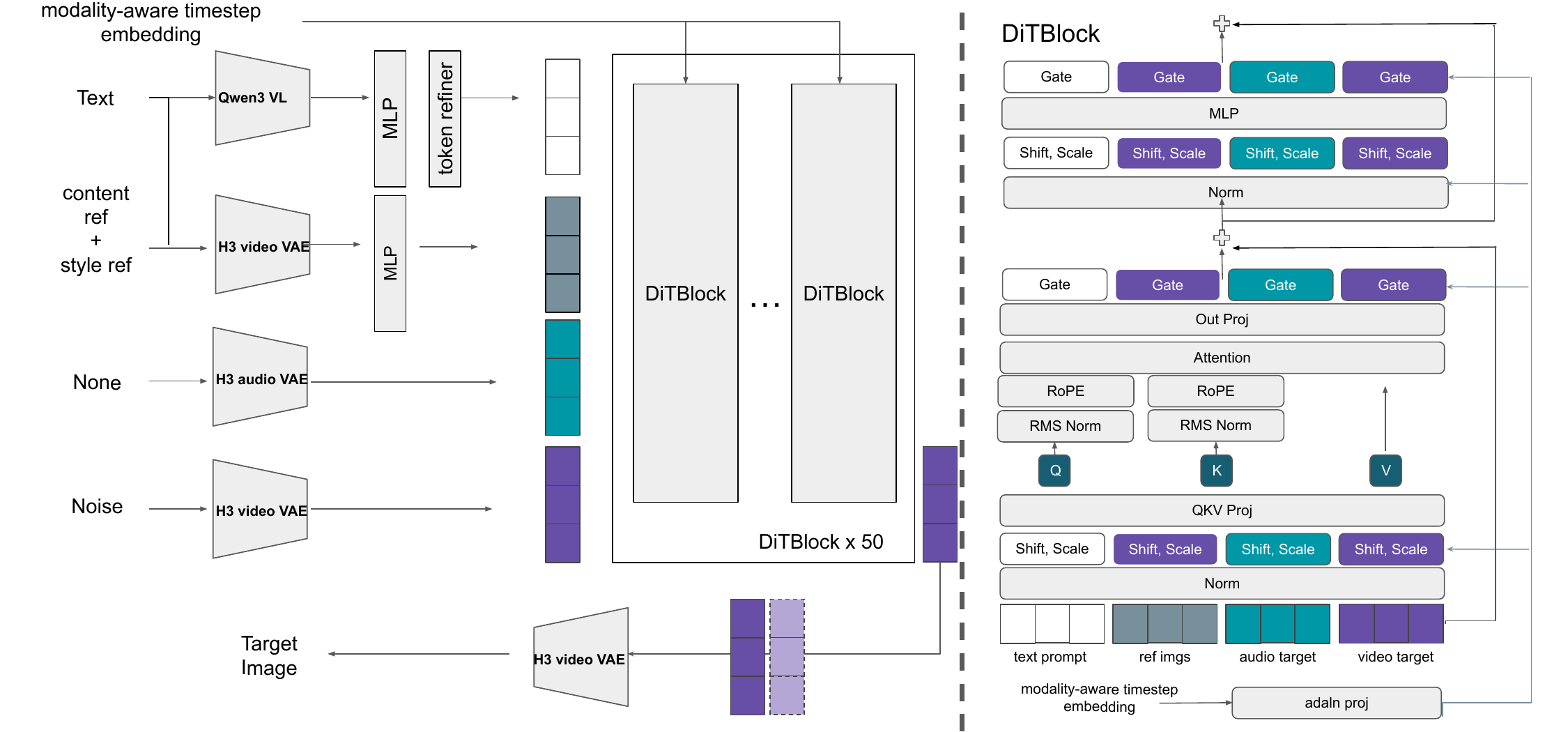}
    \captionsetup{type=figure}
    \captionof{figure}{ The structure of H3 FL2VA and DiT Block. We adapt the FL2VA to image generator given one frame video as target, with the same color in DiT Block representing the same modality of AdaLN.}
    \label{figure_h3}
    
\end{figure}

\section{Methods}
\subsection{H3 Video for Image Generation}
Shown in Figure \ref{figure_h3}, we demonstrate how to turn a H3 FL2VA model to an image generator. The prompt, first frame and second frame are fed to Qwen3-VL-32B \citep{bai2025qwen3}. The extracted  conditions are mapped by MLP and token refiner. The first and last frame (content ref and style ref) are also encoded by VAE \citep{vae} to serve as visual conditions. No audio is input to the model. The target is an one-frame video, yet is duplicated to a two-frame video for VAE decoding since one-frame decoding could be blurry. The duplicated frame is dropped after decoding. 

In the DiTBlock \citep{dit,flux2024,esser2024scaling,vaswani2017attention}, H3 utilizes a modality-aware timestep embedding to AdaLN \citep{adaln} projection. Unlike traditional AdaLN in DiT structures, H3 assigns different MLP parameters to different modalities (Qwen3-VL text embedding, vision conditions and target, audio).  Visual conditions and target share the same MLP parameters of AdaLN with different timesteps (always zero for visual conditions). The frame indices for temporal dimension of 3D RoPE \citep{rope} are set to 0,48,24 for first frame, last frame, target. This setting works fine for multi-subject image customization\citep{imagic,zhang2023forgedit,fastimagic,gpt4o,gemini3pro,flux-2-2025,promptroute,zhang2024hyper,podell2023sdxl,tan2024ominicontrol,zhang2024vp,xiao2024omnigen}. However, it does not work on style transfer task.

\subsection{Training H3 Restyle}
H3 FL2VA is a CFG-Distilled  model, which means that its CFG \citep{Ho2022ClassifierFreeDG, ddpm} is always 1.0 during inference. Such a CFG-distillation technique hides the CFG value, making it hard to SFT. If one directly trains such a CFG-distillation model, the image quality will degrade and the color will bleach. 

There are several typical methods to SFT a CFG-Distilled model. We choose to use the Anti-CFG-Distillation loss, which applies CFG to the $v_{target}$ in v-prediction rectified flow matching \citep{flowmatching,rectifiedflow},
\begin{equation}
    v_{target}=d((1-t)x_0+t\epsilon)/dt=\epsilon-x_0
\end{equation}
\begin{equation}
    v_{distill}=v_{uncond}+CFG *(v_{target}-v_{uncond})
\end{equation}
\begin{equation}
    L_{anti-CFG-distill}=(v_{distill}-v_{pred})^2
\end{equation}

The CFG in the equation is unknown. According to community findings, this value is empirically set to 4.0.

Similar with TeleStyle series \citep{telestyle, telestylev2,styleccl,qwenstyle} with  curriculum continual learning framework \citep{bengio2009curriculum,zhang2020knowledge,zhang2022tfcnet,zhangv4d,huang20204d} , the training data are [content ref, style ref, target] triplets built on CDST \citep{zhang2025cdst}. 

The optimizer is AdamW \citep{adam,adamw} 8bit, and the learning rate is 1e-4, with bf16 mixed precision training \citep{bf16}. The Lora \citep{lora} is trained with gradient checkpointing \citep{griewank2000algorithm} and blockwise-cpu-offloading.

\section{Results}
\begin{figure*}[t]
  \centering
  \includegraphics[width=1\linewidth]{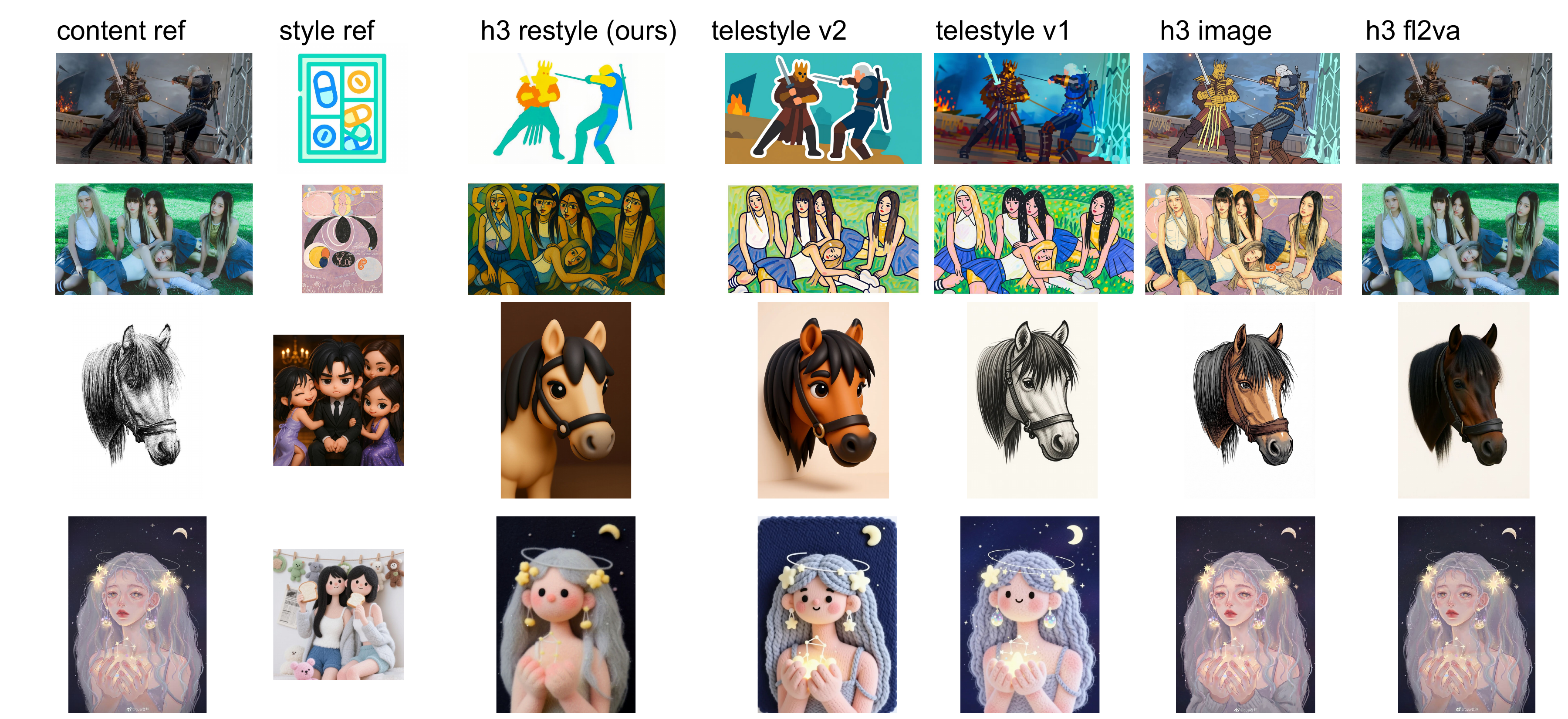}
  \caption{Comparing H3 Restyle (ours), TeleStyle V1 and V2, H3 Image and H3 FL2VA.}
  \vspace{-0.2cm}
  \label{figure_cmp}
\end{figure*}

We qualitatively compare our H3 Restyle based on FL2VA with TeleStyle V1 \citep{telestyle}, TeleStyle V2 \citep{telestylev2}, H3 FL2VA \citep{h3}, H3 Image \citep{h3image} in Figure \ref{figure_cmp}. 

The prompt for H3 Image and H3 FL2VA is "style transfer the style of $<$Picture 2$>$  to $<$Picture 1$>$".  The prompt for other models are "Style Transfer the style of Picture 2 to Picture 1, and keep the content and characteristics of Picture 1.". We could see that our H3 Restyle and TeleStyle V2 outperforms the other opponents. TeleStyle V1 performs well when the content reference is photorealistic, yet it becomes instable when the content reference is a stylized image. H3 Image seems like a model biasing towards multi-subject composer, since it is good at combining different subject reference. However, its content-preserving style transfer performs quite badly, which aims to compose content ref and style ref instead of restylization.  H3 FL2VA could not conduct style transfer. 

Beyond style transfer, we found that our H3 Restyle could complete multi-subject image customization tasks too.

\section{Conclusion}
We trained the first image restylization model based on H3 FL2VA in 2026.09, demonstrating state-of-the-art performance.

{
\bibliographystyle{ieee}
\bibliography{paper}
}
\end{document}